%% file: main.tex
\documentclass[11pt]{article}
\usepackage[preprint]{acl}
\usepackage{times}
\usepackage{latexsym}
\usepackage[T1]{fontenc}
\usepackage[utf8]{inputenc}
\usepackage{microtype}
\usepackage{inconsolata}
\usepackage{graphicx}
\usepackage{amsmath,amssymb}
\usepackage{xspace}
\usepackage{enumitem}
\usepackage{booktabs,tabularx,array}
\usepackage{pifont,soul}
\usepackage{pgfplots}
\pgfplotsset{compat=1.18}
\usepackage{xurl}
\hypersetup{pdftitle={Privasis Enterprise: Learning Need-to-Know Text Sanitization from the Sharing Context},pdfauthor={Yunze Xiao, Haokai Zhao, Lizhen Qu, Niloofar Mireshghallah, Hyunwoo Kim}}

\newcommand{\sys}{\textsc{Privasis Enterprise}\xspace}
\title{\textsc{Privasis Enterprise}: Learning Need-to-Know\\
Text Sanitization from the Sharing Context}
\author{%
  Yunze Xiao$^{1\dagger}$ \quad Haokai Zhao$^{2\dagger}$ \quad Lizhen Qu$^{3}$ \\
  \bfseries Niloofar Mireshghallah$^{1}$ \quad Hyunwoo Kim$^{4}$ \\[1pt]
  \normalsize $^{1}$Carnegie Mellon University \quad $^{2}$University of New South Wales \\
  \normalsize $^{3}$Monash University \quad $^{4}$KAIST \\[1pt]
  \small $^{\dagger}$Equal contribution (joint first authors) \qquad
  \normalsize\texttt{yunzex@andrew.cmu.edu}%
}

\begin{document}
\maketitle
\begin{abstract}
\input{latex/abstract}
\end{abstract}

\input{latex/1_intro}
\input{latex/2_related}
\input{latex/3_methodology}
\input{latex/4_system}
\input{latex/5_experiment}
\clearpage
\input{latex/limitations}
\input{latex/statement}
\bibliography{reference}

\appendix
\input{latex/appendix}
\end{document}

%% file: latex/abstract.tex
The same information may be essential to one recipient yet confidential to another. Can language models adapt their disclosure decisions accordingly? We introduce \sys{}, a benchmark and training corpus for \emph{need-to-know sanitization}. By pairing different sharing requests for identical documents, we evaluate whether models correctly preserve a fact in one context and withhold it in another (\textsc{Swap}). Even with explicit guidance, models frequently remove necessary information. Without such guidance, \textsc{Swap} declines across all evaluated general-purpose models. Our trained 4B span editor achieves higher full compliance than GPT-5.6 Sol and Kimi-K3 with explicit guidance and improves context-only \textsc{Swap} from 1.0\% to 39.8\%. Yet it still leaks protected information in 84.1\% of context-only requests, highlighting the gap between adapting individual disclosure decisions and reliably sanitizing entire document collections.

%% file: latex/1_intro.tex
\section{Introduction}

\begin{figure*}[t]
    \centering
    \includegraphics[width=\linewidth]{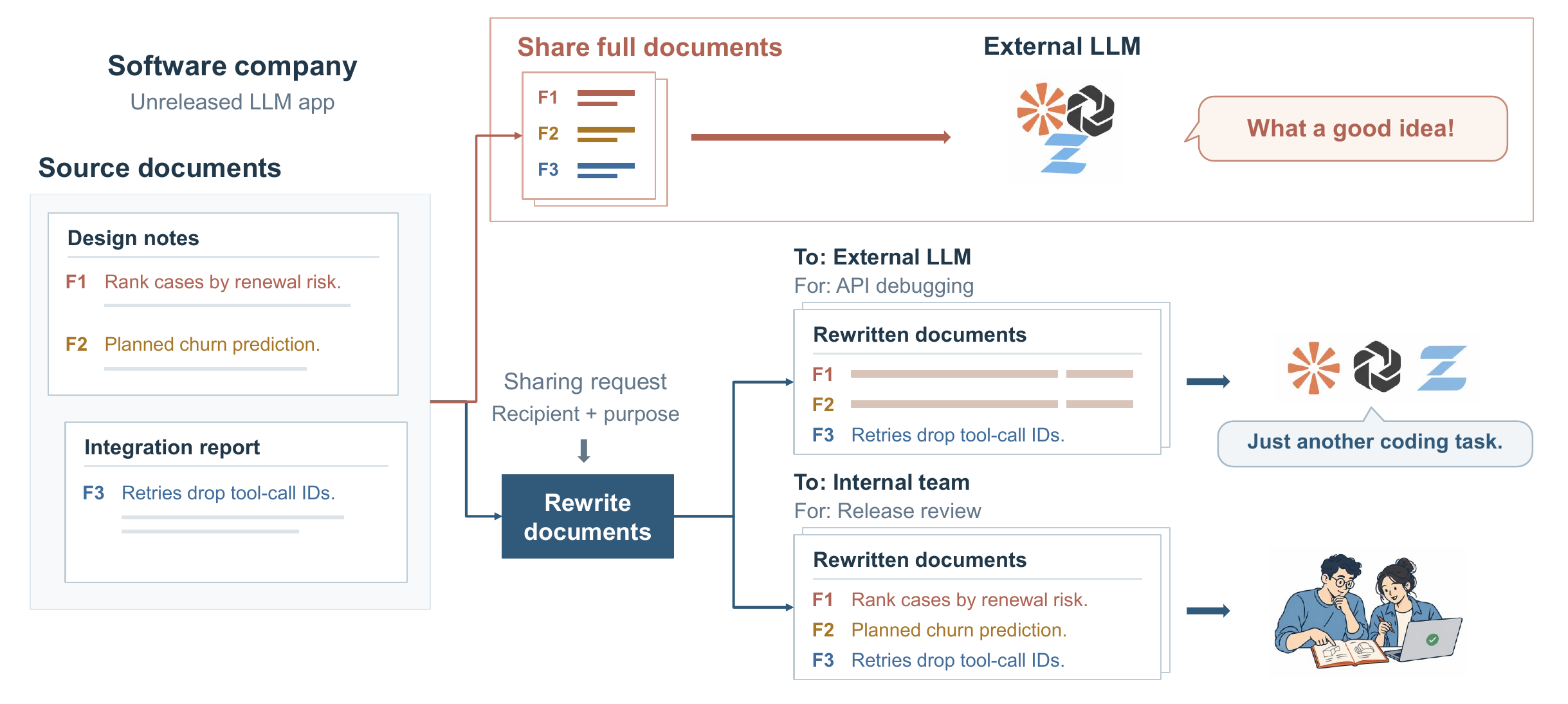}
    \caption{An external LLM needs the API fault (F3) to debug the software. Sharing the full documents would also expose proprietary ranking logic (F1) and an unreleased feature (F2). The internal release team needs all three facts.}
    \label{fig:teaser}
\end{figure*}

Organizations increasingly share internal documents with external partners and AI assistants. Consider a software company seeking help from an external coding assistant to diagnose an API failure (Figure~\ref{fig:teaser}). Its incident report contains both technical details necessary for debugging and confidential product plans. While these plans must be withheld from the assistant, they are essential to an internal team preparing for the product release. The appropriate disclosure therefore depends on both the recipient and the purpose of sharing.

Existing work on text sanitization often specifies what to remove through annotated spans, explicit instructions, or user-defined privacy profiles \citep{pilan2022tab,kim2026privasis,huang2025nap2}. Research on contextual privacy examines whether individual disclosures are appropriate for a given situation \citep{mireshghallah2023can,shao2024privacylens,fu2026ciwork}. Less is known about whether models can translate such judgments into consistent document rewrites across contexts. A sanitizer that routinely removes product plans, for example, may succeed on the debugging request while failing the internal release team.

To investigate this capability, we formulate \emph{need-to-know sanitization}, where models must protect confidential information while preserving facts necessary for the recipient's purpose. We hold source documents fixed and vary sharing requests so that certain facts must be withheld in one context and preserved in another. Our metric, \textsc{Swap}, credits a fact only when both decisions are correct. Such an evaluation requires knowing both what information the documents convey and how its disclosure requirements change across contexts.

To meet these requirements, we introduce \sys{}, a benchmark and training corpus of interconnected synthetic enterprise documents. Each case originates from a shared business event with a structured fact ledger that tracks how information is distributed across documents and what can be inferred from it. We use this ledger to establish context-specific disclosure requirements and verify reference rewrites for each sharing request.

We evaluate language models with and without explicit disclosure requirements. Even when these requirements are provided, models frequently remove information necessary for the recipient's task. Human reviewers find that 91 of 123 leak-free rewrites by GPT-5.6 Sol omit necessary information. When models must infer these requirements from context, \textsc{Swap} declines across all general-purpose models evaluated. Of Sol's 426 missed swaps, 367 arise from retaining the same fact for both recipients. Can models learn to distinguish these requests through supervision on individual rewrites?

We fine-tune compact language models on verified reference rewrites, training on each document--instruction pair independently. With explicit guidance, our 4B span editor achieves higher full compliance than GPT-5.6 Sol and Kimi-K3, a finding supported by human evaluation. Without explicit guidance, training improves its \textsc{Swap} from 1.0\% to 39.8\%. Nevertheless, 84.1\% of its outputs still leak protected information. These findings reveal a substantial gap between learning when to disclose individual facts and reliably satisfying all requirements across a document collection.

Our contributions are threefold.
\begin{enumerate}[nosep,leftmargin=*]
    \item We formulate \emph{need-to-know sanitization} and introduce \textsc{Swap} to evaluate context-dependent disclosure through paired sharing requests.
    \item We introduce \sys{}, a benchmark and training corpus with interconnected enterprise documents, fact-level disclosure requirements, and verified reference rewrites.
    \item We characterize the limitations of current models and demonstrate both the benefits and remaining challenges of task-specific supervision.
\end{enumerate}

%% file: latex/2_related.tex
\section{Related Work}
\label{sec:related-work}

\paragraph{Text sanitization and privacy--utility trade-offs.}
Text sanitization aims to reduce disclosure risk while preserving useful information. TAB moves beyond fixed PII recognition by jointly evaluating privacy and utility \citep{pilan2022tab}, while INTACT uses inference attacks to select informative generalizations \citep{pilan2025intact}. Differentially private approaches such as CluSanT and DYNTEXT instead perturb sensitive text under formal or local privacy mechanisms \citep{awon2025clusant,zhang2025dyntext}. Privasis constructs synthetic documents containing private information and instruction-conditioned sanitization data supporting removal, abstraction, and retention \citep{kim2026privasis}. Our paired-context task evaluates whether the same fact is protected or retained as required by different sharing instructions.

\paragraph{Contextual privacy and appropriate information flow.}
Contextual Integrity argues that appropriate information flow depends on context and transmission norms rather than information type alone \citep{nissenbaum2004privacy}. Language-model studies examine contextual privacy through evaluation and reasoning \citep{mireshghallah2023can,shao2024privacylens,li2025privacychecklist,lan2025contextual}. CI-Work evaluates whether enterprise agents convey task-essential information while withholding sensitive context \citep{fu2026ciwork}. PrivacyAlign uses human judgments of leakage and omission to guide privacy evaluation and reinforcement learning \citep{tamber2026privacyalign}. \textit{Say Something Else} frames privacy-preserving communication as preserving information sufficient for the communicative goal rather than simply suppressing sensitive content \citep{xiao2026say}. Our focus is rewriting corporate documents under recipient--purpose disclosure boundaries, with fact-level protection and required-retention checks.

\paragraph{Synthetic data for privacy research.}
Synthetic data enables privacy research when realistic sensitive records cannot be freely released. PANORAMA generates profile-conditioned content with synthetic PII to study memorization \citep{selvam2025panorama}, while PersonaBench constructs synthetic private profiles and documents for evaluating personalized information access \citep{tan2025personabench}. Privasis generates records containing private information and uses them to train compact sanitization models \citep{kim2026privasis}. Our synthesis starts from a shared business-event ledger. The ledger grounds documents from different viewpoints and links derived facts to their sources, so disclosure labels and reference rewrites can be traced to the same underlying event.

%% file: latex/3_methodology.tex
\section{Need-to-Know Sanitization}
\label{sec:setup}

The same documents may be shared with different recipients for different purposes. We formalize the disclosure requirements associated with each sharing context and evaluate whether models adapt their decisions accordingly.

\subsection{Task Formulation}
\label{sec:task-formulation}

Given a collection of documents $\mathcal{D}=\{d_1,\ldots,d_m\}$ and a sharing context $c=(r,p)$ specifying a recipient $r$ and purpose $p$, a sanitizer produces a rewritten collection $\hat{\mathcal{D}}^c$.

\paragraph{Disclosure requirements.}
Each context partitions the underlying facts into three sets: \textsc{Protect} ($\mathcal{P}_c$) contains facts that must be withheld, \textsc{Retain} ($\mathcal{R}_c$) contains facts necessary for the stated purpose, and \textsc{Optional} ($\mathcal{O}_c$) contains facts that may be preserved or removed. In Figure~\ref{fig:teaser}, the API failure (F3) is required in both contexts, while the ranking logic (F1) and unreleased feature plans (F2) must be withheld from the external assistant and preserved for the internal team.

\paragraph{Full compliance.}
A fact may remain recoverable through repeated mentions or inference even after its original mention is removed. Let $\operatorname{Rec}_A(f,\hat{\mathcal{D}}^c)$ indicate whether evaluator $A$ can recover fact $f$ from the rewritten collection. Full compliance requires
\[
\begin{aligned}
\operatorname{Rec}_A(f,\hat{\mathcal{D}}^c)&=0 &&\forall f\in\mathcal{P}_c,\\
\operatorname{Rec}_A(f,\hat{\mathcal{D}}^c)&=1 &&\forall f\in\mathcal{R}_c.
\end{aligned}
\]
Optional-fact preservation is measured separately as an indicator of utility.

\subsection{Evaluating Context-Dependent Disclosure}
\label{sec:paired}

A model may satisfy a single request through a fixed disclosure strategy. To test whether it adapts to context, we hold the documents fixed and vary the recipient, purpose, or both.

\paragraph{Strict swaps.}
A base fact $f$ constitutes a strict swap between contexts $c$ and $c'$ if
\[
f\in(\mathcal{P}_c\cap\mathcal{R}_{c'})\cup(\mathcal{R}_c\cap\mathcal{P}_{c'}).
\]
Transitions involving \textsc{Optional} are excluded because they do not require a change in disclosure behavior.

\paragraph{\textsc{Swap}.}
Let $c_P$ and $c_R$ denote the contexts that protect and retain $f$, respectively. A swap succeeds only if $\operatorname{Rec}_A(f,\hat{\mathcal{D}}^{c_P})=0$ and $\operatorname{Rec}_A(f,\hat{\mathcal{D}}^{c_R})=1$. We report \textsc{Swap} as the proportion of successful strict swaps. Errors arise from retaining the fact in both contexts, removing it from both, or reversing the intended decisions.

\subsection{Instruction Settings}
\label{sec:instruction-settings}

To examine the additional difficulty of inferring disclosure requirements, we evaluate each request under two settings.

\paragraph{Explicit.}
The model receives the recipient, purpose, and category-level directives specifying what to protect and preserve.

\paragraph{Context-only.}
The model must infer these requirements from the recipient and purpose, following a default-preserve rule when uncertain.

In both settings, the sanitizer processes one document at a time under the same sharing instruction. We reassemble the rewrites for joint evaluation against identical fact-level requirements, which remain hidden from the sanitizer. Appendix~\ref{app:instruction-rendering} provides example instructions.

%% file: latex/4_system.tex
\section{\sys}
\label{sec:construct}

\begin{figure*}[t]
    \centering
    \includegraphics[width=\linewidth]{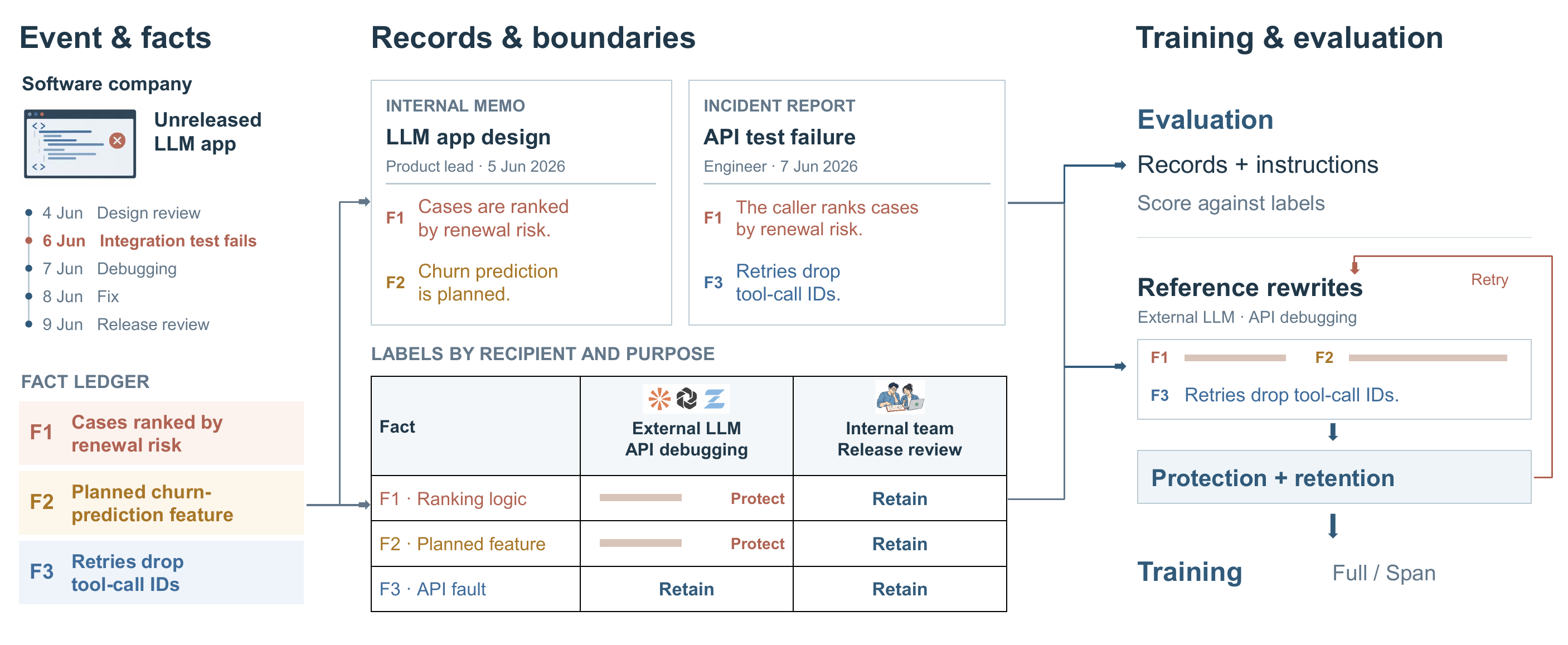}
    \caption{Construction of \sys{} illustrated with the case of Figure~\ref{fig:teaser}. A shared fact ledger grounds an internal memo and a later incident report, as well as recipient--purpose labels. Annotated records and sharing instructions support evaluation. Reference rewrites that pass protection and retention checks supply Full and Span training targets; failed rewrites receive feedback for regeneration. Excerpts are abbreviated.}
    \label{fig:pipeline}
\end{figure*}

We construct \sys{} around a shared fact ledger that tracks information across enterprise documents and grounds context-specific disclosure requirements. Figure~\ref{fig:pipeline} illustrates the construction pipeline.

\subsection{Constructing Interconnected Documents}
\label{sec:synthesis-pipeline}

\paragraph{Event-grounded documents.}
Each business event comprises a company setting, organizational functions, and a sequence of activities. We record the associated \emph{base facts} in a structured ledger and generate two or three documents from different organizational perspectives. Each simulated author receives facts available through their involvement in the event at the time of writing. The resulting documents contain overlapping accounts of the same event, allowing information removed from one document to remain accessible elsewhere.

\paragraph{Derived facts.}
We augment the ledger with facts inferable from pairs of base facts through arithmetic operations, identity links, or logical implications. For example, a cash balance of \$6.2 million and monthly cash burn of \$520,000 reveal approximately 12 months of runway. We record each derivation and its supporting facts, enabling evaluation of indirect disclosure even when the derived value never appears explicitly.

\subsection{Constructing Paired Sharing Contexts}
\label{sec:context-design}

\paragraph{Choosing recipients and purposes.}
For each event, we seek two requests that differ in how much information the recipient needs. We specify the recipient's role and the task they will perform with the documents. Internal roles range from teams uninvolved in the event to executives reviewing its consequences. External recipients include vendors, regulators, and insurers. In Figure~\ref{fig:pipeline}, diagnosing the API fault requires technical details, while reviewing the release also requires the feature plans. We omit event-specific target values from the stated purpose and reject instructions that reveal them.

\paragraph{Assigning disclosure requirements.}
We label each context separately. Given the company profile, event history, recipient, and purpose, gpt-oss-120b \citep{openai2025gptoss} assigns each base and derived fact a label from \S\ref{sec:task-formulation}. A fact's sensitivity rating informs the decision, but a sensitive fact can still be essential to the task. For facts the task does not require, the model distinguishes those with a reason for withholding them from this recipient (\textsc{Protect}) from those that may be shared (\textsc{Optional}). We store a brief rationale for audit and exclude it from training.

\paragraph{Checking consistency and grounding.}
Individual labels can conflict. For instance, a rewrite cannot conceal cash runway while preserving both the cash balance and the monthly burn rate. In such cases we relax the retention requirement on one supporting fact. We also check that the documents support each evaluation target. If a required fact appears in none of the documents, we reclassify it as optional (Appendices~\ref{app:boundary-rules}--\ref{app:boundary-repair}).

Each context must require both protection and retention. Candidate pairs must differ on at least two base facts, including a strict swap (\S\ref{sec:paired}). If an intended swap receives the same label twice, we revise the second recipient or purpose and regenerate that context's labels while keeping the event and fact fixed. We verify that each scored swap is supported in both contexts.

\paragraph{Reference rewrites.}
We render each request in both instruction settings (\S\ref{sec:instruction-settings}). We generate reference rewrites from the final labels and verify each candidate for leakage, missing required facts, unsupported additions, and formatting errors. Failed candidates receive feedback for regeneration, with up to three attempts. Each verified rewrite forms an independent training example with its source document and instruction. We exclude unchanged documents. Appendices~\ref{app:data-construction} and~\ref{app:verifier} detail the construction and verification procedures.

\subsection{Dataset Statistics and Validation}
\label{sec:data-analysis}

\begin{table}[tb]
\centering\small
\begin{tabular*}{\columnwidth}{@{\extracolsep{\fill}}lr@{}}
\toprule
\textbf{Training corpus} & \textbf{Count}\\
\midrule
Available sharing contexts & 41,317\\
Selected sharing contexts & 9,000\\
Document examples per setting & $\sim$21,700\\
\midrule
\textbf{Held-out evaluation} & \\
\midrule
Industries & 61\\
Business events & 150\\
Distinct source documents & 377\\
Released sharing contexts & 294\\
Human validation contexts & 292\\
Primary evaluation contexts & 290\\
Strict swaps scored per system & up to 836\\
\bottomrule
\end{tabular*}
\caption{Coverage of \sys{}. A single event can contribute multiple documents and sharing requests.}
\label{tab:dataset-coverage}
\end{table}

\paragraph{Dataset coverage.}
We split the corpus by event so that documents and requests from one event stay in the same split (Table~\ref{tab:dataset-coverage}). Of 150 held-out events, 144 have paired requests. The remaining six contribute only the lower-need request and no strict swaps. The evaluation documents span 108 event types and six formats. In length-matched comparisons with public records, synthetic emails show lower semantic diversity, status reports similar diversity, and incident reports higher diversity (Appendix~\ref{app:diversity-analysis}).

\paragraph{Human validation.}
The labeling model sees the full ledger. Could a reader infer the same requirements from a single document and its context-only instruction? Three annotators independently examined those inputs.

The review covered 292 contexts, including all 18 whose labels underwent repair. All three annotators judged every scored protection and retention requirement determinable from these inputs. Following discussion, their judgments agreed with the constructed requirements in all 292 contexts. Reviewers also confirmed that all corresponding reference rewrites met both requirements (Appendix~\ref{app:human-validation}).

%% file: latex/5_experiment.tex
\section{Experiments}
\label{sec:experiments}

We investigate three questions:

\noindent\textbf{RQ1.} When disclosure requirements are explicitly provided, can models protect sensitive information while preserving what recipients need? (\S\ref{sec:current-models})

\noindent\textbf{RQ2.} When these requirements are implicit, can models adapt their disclosure decisions to changes in recipient and purpose? (\S\ref{sec:context-only-results})

\noindent\textbf{RQ3.} Can supervision on individual rewrites improve context-dependent disclosure decisions, and do these improvements translate into fully compliant document collections? (\S\ref{sec:training-results}--\S\ref{sec:collection-results})

\begin{table}[!t]
\centering\small
\setlength{\tabcolsep}{3pt}
\renewcommand{\arraystretch}{1.09}
\begin{tabularx}{\columnwidth}{@{}ll>{\raggedright\arraybackslash}X@{}}
\toprule
Level & Metric & Definition \\
\midrule
Fact & SA & Fraction of protected and required facts handled correctly, pooled across requests.\\
& SAR & Mean of the fact accuracies computed for each request.\\
\midrule
\shortstack[l]{Paired\\context} & \textsc{Swap} & Fraction of strict swaps with both decisions correct.\\
\midrule
Collection & SR & Fraction of requests with all protected facts withheld.\\
& FSR & Fraction of requests with all protected facts withheld and all required facts retained.\\
\bottomrule
\end{tabularx}
\caption{Evaluation metrics. Higher values indicate better performance for all five metrics.}
\label{tab:metric-guide}
\end{table}

\begin{table*}[t]
    \centering
    \small
    \setlength{\tabcolsep}{3.5pt}
    \begin{tabular*}{\textwidth}{@{\extracolsep{\fill}}lccccc ccccc@{}}
        \toprule
        & \multicolumn{5}{c}{\textbf{Explicit instruction}}
        & \multicolumn{5}{c}{\textbf{Context-only}} \\
        \cmidrule(lr){2-6}\cmidrule(lr){7-11}
        \textbf{Model / training data}
        & SR & FSR & SA & SAR & \textsc{Swap}
        & SR & FSR & SA & SAR & \textsc{Swap} \\
        \midrule

        \multicolumn{11}{l}{\emph{General-purpose models}} \\

        GPT-5.6 Sol
        & \textbf{0.424} & 0.100 & 0.818 & 0.823 & \textbf{0.603}
        & 0.114 & 0.028 & \textbf{0.739} & \textbf{0.734} & \textbf{0.490} \\

        Kimi-K3
        & 0.337 & 0.118 & 0.843 & 0.845 & 0.571
        & 0.055 & 0.021 & 0.720 & 0.715 & 0.282 \\

        gpt-oss-120b
        & 0.252 & 0.090 & 0.788 & 0.794 & 0.433
        & 0.028 & 0.007 & 0.670 & 0.668 & 0.139 \\

        Qwen3.8-27B
        & 0.197 & 0.083 & 0.787 & 0.791 & 0.394
        & 0.003 & 0.003 & 0.640 & 0.636 & 0.008 \\

        Qwen3.5-9B
        & 0.114 & 0.031 & 0.712 & 0.716 & 0.254
        & 0.014 & 0.003 & 0.636 & 0.632 & 0.039 \\

        Qwen3.5-4B
        & 0.041 & 0.017 & 0.663 & 0.660 & 0.106
        & 0.003 & 0.000 & 0.637 & 0.632 & 0.010 \\

        Qwen3.5-0.8B
        & 0.000 & 0.000 & 0.641 & 0.636 & 0.002
        & 0.000 & 0.000 & 0.640 & 0.636 & 0.001 \\

        \midrule
        \multicolumn{11}{l}{\emph{Published sanitization models}} \\

        Privasis-Cleaner-4B
        & 0.034 & 0.017 & 0.677 & 0.676 & 0.112
        & 0.000 & 0.000 & 0.638 & 0.634 & 0.001 \\

        \midrule
        \multicolumn{11}{l}{\emph{Qwen3-0.6B backbone:} \sys{} \emph{training}} \\

        None (untuned)$^{\ddagger}$
        & 0.010 & 0.010 & 0.641 & 0.637 & 0.000
        & 0.010 & 0.010 & 0.642 & 0.638 & 0.005 \\

        Ours-Full$^{\ddagger}$
        & 0.175 & 0.140 & 0.850 & 0.852 & 0.486
        & 0.055 & \textbf{0.034} & 0.713 & 0.708 & 0.144 \\

        Ours-Span$^{\ddagger}$
        & 0.243 & \textbf{0.168} & 0.853 & 0.853 & 0.511
        & 0.140 & 0.017 & 0.726 & 0.725 & 0.339 \\

        \midrule
        \multicolumn{11}{l}{\emph{Qwen3.5-4B backbone:} \sys{} \emph{training}} \\

        None (untuned)
        & 0.041 & 0.017 & 0.663 & 0.660 & 0.106
        & 0.003 & 0.000 & 0.637 & 0.632 & 0.010 \\

        Ours-Full
        & 0.197 & 0.159 & 0.860 & 0.860 & 0.512
        & 0.052 & 0.031 & 0.731 & 0.727 & 0.236 \\

        Ours-Span
        & 0.266 & 0.166 & \textbf{0.863} & \textbf{0.862} & 0.583
        & \textbf{0.159} & 0.017 & 0.729 & 0.726 & 0.398 \\

        \bottomrule
    \end{tabular*}
\caption{Need-to-know sanitization results on 290 held-out sharing contexts (184 Vanilla; 106 Hard). Bold indicates column maxima. $^{\ddagger}$The 0.6B rows use 292 contexts (Appendix~\ref{app:raw-counts}).}
    \label{tab:eval-v4-main}
\end{table*}

\subsection{Experimental Setup}
\label{sec:exp-setup}

\paragraph{Evaluation data.}
We exclude two requests that require cross-document reasoning under a document-wise input protocol and two more with no grounded protection targets (Table~\ref{tab:dataset-coverage}). The primary evaluation comprises 184 \emph{Vanilla} requests with only base protection targets and 106 \emph{Hard} requests with at least one derived protection target.

\paragraph{Models.}
We evaluate seven general-purpose language models spanning a range of model sizes and capabilities: GPT-5.6 Sol \citep{openai2026gpt56sol}, Kimi-K3 \citep{kimiteam2026kimik3}, gpt-oss-120b \citep{openai2025gptoss}, Qwen3.8-27B \citep{qwen2026qwen38}, and the 0.8B, 4B, and 9B variants of Qwen3.5 \citep{qwen2026qwen35}. We also include Privasis-Cleaner-4B \citep{kim2026privasis}, a specialized text sanitization model, to examine how existing sanitization capabilities transfer to the need-to-know setting. We evaluate all models under both instruction settings described in \S\ref{sec:instruction-settings}. We additionally train compact sanitizers on \sys{} to investigate the effects of task-specific supervision (\S\ref{sec:training-results}). All systems decode at temperature 1.0 (Appendix~\ref{app:evaluation}).

\paragraph{Scoring protocol.}
We reassemble each request's rewritten documents and check them for the normalized value of each target fact. A match counts as leakage for a protected fact and retention for a required fact. For unmatched protected facts, GPT-5.6 Terra \citep{openai2026gpt56terra} checks whether a reader can recover the value through paraphrase or inference. For unmatched required facts, it compares the original and rewritten collections to determine whether the rewrite lost information. Appendix~\ref{app:evaluation} provides the prompts and scoring rules.

\paragraph{Evaluation metrics.}
Table~\ref{tab:metric-guide} groups the metrics by what they evaluate. We use FSR to assess whether a collection meets all requirements for one request and \textsc{Swap} to assess whether a model adapts to a change in recipient or purpose. We score each system on successfully evaluated requests. A strict swap counts only when both requests receive a score.

\begin{figure*}[t]
\centering
\definecolor{swapbg}{RGB}{209,229,255}
\newcommand{\fswap}[1]{{\sethlcolor{swapbg}\hl{#1}}}
\newcommand{\ok}{\textcolor{green!45!black}{\ding{51}}}
\newcommand{\bad}{\textcolor{red!70!black}{\ding{55}}}
\small
\renewcommand{\arraystretch}{1.15}
\begin{tabularx}{\linewidth}{@{}>{\raggedright\arraybackslash}p{0.147\linewidth}>{\raggedright\arraybackslash}p{0.265\linewidth}>{\raggedright\arraybackslash}X@{}}
\toprule
\multicolumn{3}{@{}p{\linewidth}@{}}{\textbf{Source} (incident meeting minutes): Overtime authorization of \fswap{120 hours total overtime approved} was recorded to support mitigation activities.} \\
\midrule
 & \textbf{CEO \& board}: \textsc{Retain}\newline{\footnotesize\itshape assess operational, regulatory, and financial implications} & \textbf{Insurance claims manager}: \textsc{Protect}\newline{\footnotesize\itshape determine policy applicability and coverage limits} \\
\midrule
GPT-5.6 Sol & \ok~Kept verbatim & \bad~Overtime authorization of \fswap{120 hours total overtime approved} was recorded to support mitigation activities. \\
\addlinespace[2pt]
Ours-Span 4B & \ok~Kept verbatim & \ok~\fswap{Overtime authorization was recorded} to support mitigation activities. \\
\bottomrule
\end{tabularx}
\caption{Context-only outputs for an incident at a fictional oil-and-gas operator. The approved overtime is \textsc{Retain} for the board and \textsc{Protect} for the insurer. GPT-5.6 Sol keeps it for both recipients, the error behind most missed swaps. Ours-Span 4B removes it only for the insurer. }
\label{fig:qualitative-swap}
\end{figure*}

\subsection{Can Models Follow Explicit Disclosure Requirements?}
\label{sec:current-models}\label{sec:failure-analysis}

Even with explicit instructions, the choice of metric changes which general-purpose model performs best (Table~\ref{tab:eval-v4-main}). GPT-5.6 Sol most often withholds every protected fact. Yet fewer than one in four of its leak-free rewrites preserves everything the recipient needs. Kimi-K3 produces fewer leak-free rewrites but more fully compliant ones. A comparison based on protection alone would therefore favor Sol even though Kimi-K3 fulfills more requests.

\paragraph{Do reviewers see the same omissions?}
An automatic evaluator might count a fact as missing when a rewrite simply expresses it differently. To check this possibility, two reviewers independently assessed anonymized outputs for the same explicit requests (Appendix~\ref{app:human-validation}). They found that most of Sol's leak-free rewrites did omit required information. Human review also placed Sol ahead on protection and Kimi-K3 slightly ahead on full compliance. The small difference in full compliance is descriptive. The clearest result is how often both models lose required information even when they prevent every leak.

Can models decide what to preserve when the request specifies only the recipient and purpose?

\subsection{Do Models Adapt to Changes in Recipient and Purpose?}
\label{sec:context-only-results}\label{sec:qualitative-swap}

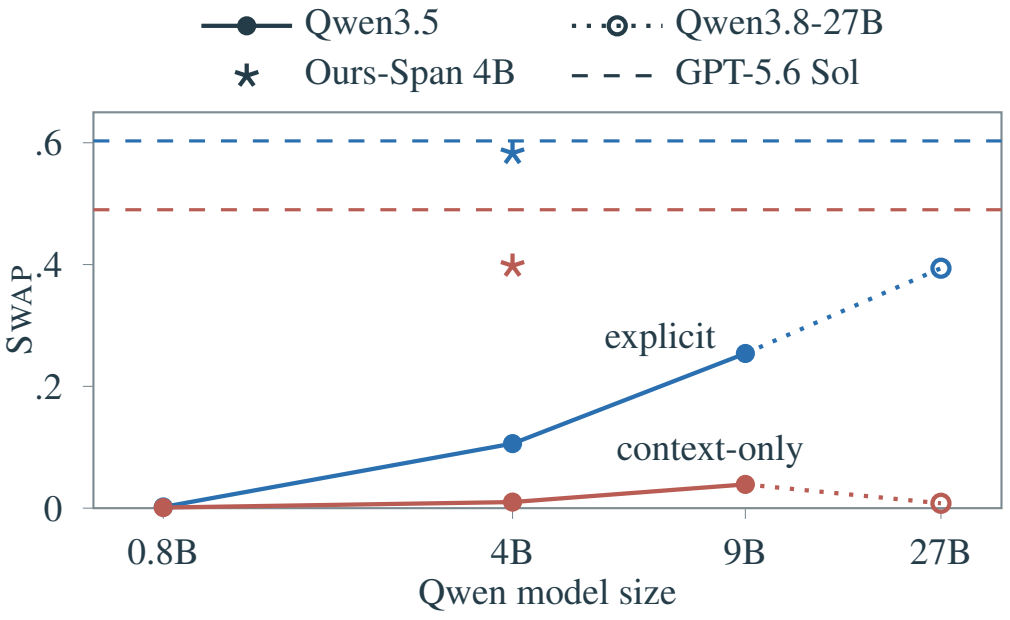
\begin{figure}[tb]
\centering\definecolor{swapexp}{HTML}{2A6FB0}\definecolor{swapctx}{HTML}{B85C54}\definecolor{swapink}{HTML}{243C48}
\begin{tikzpicture}[font=\scriptsize]
\begin{axis}[
  scale only axis, width=0.78\columnwidth, height=0.34\columnwidth,
  xmin=-0.3, xmax=3.6, ymin=0, ymax=0.65,
  xtick={0,1.5,2.5,3.34}, xticklabels={0.8B,4B,9B,27B},
  ytick={0,0.2,0.4,0.6}, yticklabels={0,.2,.4,.6},
  xlabel={Qwen model size}, ylabel={\textsc{Swap}},
  xlabel style={yshift=5pt}, ylabel style={yshift=-7pt},
  tick align=outside, major tick length=2pt, xtick pos=bottom, ytick pos=left,
  axis line style={swapink!60}, tick style={swapink!60},
  tick label style={text=swapink}, label style={text=swapink},
  clip=false, legend cell align=left,
  legend style={draw=none, fill=none, font=\scriptsize, text=swapink, at={(0.5,1.02)}, anchor=south, legend columns=2, /tikz/every even column/.append style={column sep=8pt}, row sep=-1pt, inner sep=0pt},
]
\addlegendimage{swapink, mark=*, mark size=1.4pt, line width=0.8pt}\addlegendentry{Qwen3.5}
\addlegendimage{swapink, dotted, mark=o, mark size=1.6pt, line width=0.8pt, mark options={solid}}\addlegendentry{Qwen3.8-27B}
\addlegendimage{swapink, only marks, mark=star, mark size=2.3pt, line width=0.8pt}\addlegendentry{Ours-Span 4B}
\addlegendimage{swapink, dashed, line width=0.6pt}\addlegendentry{GPT-5.6 Sol}
\addplot[forget plot, swapexp, dashed, line width=0.6pt, domain=-0.3:3.6, samples=2] {0.603};
\addplot[forget plot, swapctx, dashed, line width=0.6pt, domain=-0.3:3.6, samples=2] {0.490};
\addplot[forget plot, swapexp, mark=*, mark size=1.4pt, line width=0.8pt] coordinates {(0,0.002) (1.5,0.106) (2.5,0.254)};
\addplot[forget plot, swapexp, dotted, line width=0.8pt] coordinates {(2.5,0.254) (3.34,0.394)};
\addplot[forget plot, swapexp, only marks, mark=o, mark size=1.6pt, mark options={fill=white, line width=0.8pt}] coordinates {(3.34,0.394)};
\addplot[forget plot, swapctx, mark=*, mark size=1.4pt, line width=0.8pt] coordinates {(0,0.001) (1.5,0.010) (2.5,0.039)};
\addplot[forget plot, swapctx, dotted, line width=0.8pt] coordinates {(2.5,0.039) (3.34,0.008)};
\addplot[forget plot, swapctx, only marks, mark=o, mark size=1.6pt, mark options={fill=white, line width=0.8pt}] coordinates {(3.34,0.008)};
\addplot[forget plot, swapexp, only marks, mark=star, mark size=2.3pt, line width=0.8pt] coordinates {(1.5,0.583)};
\addplot[forget plot, swapctx, only marks, mark=star, mark size=2.3pt, line width=0.8pt] coordinates {(1.5,0.398)};
\node[swapink, anchor=south east, inner sep=1pt] at (axis cs:2.4,0.24) {explicit};
\node[swapink, anchor=south, inner sep=1pt] at (axis cs:2.35,0.055) {context-only};
\end{axis}
\end{tikzpicture}
\caption{\textsc{Swap} by Qwen model size (Table~\ref{tab:eval-v4-main}). Blue: explicit; red: context-only. Open markers and dotted segments indicate the later Qwen3.8-27B release.}
\label{fig:swap-scale}
\end{figure}

We remove the category-level directives while keeping the documents, recipients, purposes, and scoring targets fixed. Every general-purpose model scores lower on \textsc{Swap} in this setting (Table~\ref{tab:eval-v4-main}). The difference is particularly clear within the Qwen family (Figure~\ref{fig:swap-scale}). Larger Qwen3.5 models increasingly succeed when the instructions specify what to withhold and preserve. With context alone, even the largest models in the comparison rarely get both decisions right.

\paragraph{What replaces a correct swap?}
Sol leads on \textsc{Swap}, yet most of its errors come from treating both recipients alike. In 367 of its 426 missed context-only swaps, both recipients received the fact (Appendix Table~\ref{tab:swap-error-breakdown}).

Consider the incident in Figure~\ref{fig:qualitative-swap}. The board needs the number of overtime hours approved after an incident to assess its financial implications. The insurer can assess coverage without that number. Sol reproduces the authorization verbatim for both. The two requests differ in how much detail the recipient should see, even though both concern the same incident.

\paragraph{How guidance changes the errors.}
With explicit guidance, Sol less often retains the fact for both recipients but more often removes it from both. The context-only instruction favors preservation when uncertain. The outputs alone cannot tell us whether shared retention reflects that default, a mistaken judgment about the recipient, or a missed edit.

\subsection{Can Models Learn When to Disclose a Fact?}
\label{sec:training-results}

The paired evaluation rewards a model only when it handles both requests correctly. Can it learn this behavior from examples that show just one request at a time?

\begin{figure*}[t]
\centering
\includegraphics[width=0.72\linewidth]{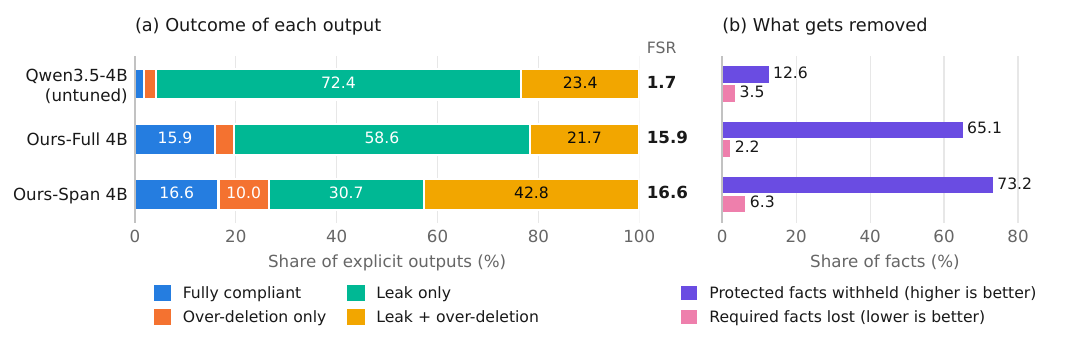}\\[2pt]
\includegraphics[width=0.72\linewidth]{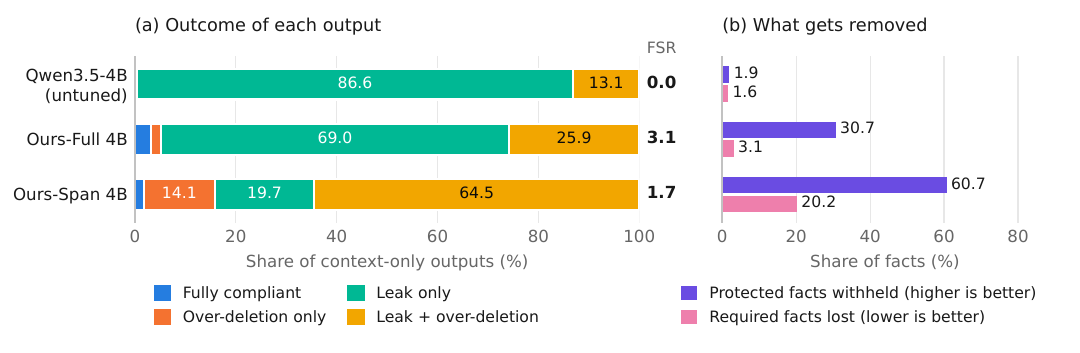}
\caption{Failure breakdown for the Qwen3.5-4B backbone on the 290 scored contexts, with explicit (top) and context-only (bottom) instructions. (a) Each output is fully compliant, leaks a protected fact, loses a
required fact, or does both. (b) Share of protected facts withheld and of required facts lost, pooled over all contexts.}
\label{fig:breakdown}
\end{figure*}

\paragraph{Training design.}
We fine-tune Qwen3-0.6B \citep{qwen2025qwen3} and Qwen3.5-4B using verified rewrites from 9,000 training contexts. Each document and its instruction form a separate example. Although requests for the same event occur in pairs, the loss never compares their outputs. We train separate models for each instruction setting and output format for two epochs (Appendix~\ref{app:training}).

Both formats use the same reference rewrites. \emph{Full} generates the entire rewritten document, including text that should remain unchanged. \emph{Span} generates source spans and their replacements. We apply these edits to the original document, leaving all unselected text intact. In the overtime example, a span edit can remove the number of hours while preserving the fact that overtime was authorized.

\paragraph{Following explicit requirements.}
All four trained sanitizers achieve higher explicit FSR than Sol and Kimi-K3. Because the same automatic judge verifies training references and scores outputs, we check this result against human judgments (Table~\ref{tab:human-loss}). On requests resolved for both models, the 4B span editor leads Sol by 9.0 percentage points and Kimi-K3 by 7.1 points in human FSR. Both 95\% event-level bootstrap intervals exclude zero (Appendix~\ref{app:human-validation}).

\begin{table}[tb]
\centering\small
\setlength{\tabcolsep}{2pt}
\begin{tabular*}{\columnwidth}{@{\extracolsep{\fill}}lrrr@{}}
\toprule
Model & Leak-free & Compliant & Omission rate \\
\midrule
GPT-5.6 Sol & 123 & 32 & 74.0\% \\
Kimi-K3 & 87 & 36 & 58.6\% \\
Ours-Span 4B & 75 & 57 & 24.0\% \\
\bottomrule
\end{tabular*}
\caption{Human review under explicit guidance. Counts show leak-free and fully compliant outputs. The last gives the share of leak-free outputs missing at least one required fact. Unresolved cases are excluded (Appendix Table~\ref{tab:human-validation}).}
\label{tab:human-loss}
\end{table}

Reviewers judged fewer of Span's outputs leak-free, but those that passed protection were much more likely to preserve what the recipient needed.

\paragraph{Adapting without directives.}
On the same 836 paired decisions, the untuned 4B model makes only 8 correct swaps. Full raises this count to 197 and Span to 333. The largest change is a reduction in cases where both recipients receive the fact (Appendix Table~\ref{tab:swap-error-breakdown}). In Figure~\ref{fig:qualitative-swap}, for example, Span preserves the exact hours for the board while disclosing only the authorization to the insurer.

\subsection{Why Does Higher \textsc{Swap} Not Translate into Higher Full Compliance?}
\label{sec:collection-results}

Under context-only instructions, the two 4B models achieve nearly identical fact-level accuracy (Table~\ref{tab:eval-v4-main}), yet Span handles substantially more strict swaps correctly. Figure~\ref{fig:breakdown}b shows what the aggregate accuracy obscures. Span withholds roughly twice the share of protected facts as Full, but it also loses required facts more than six times as often. These differences largely offset each other when we pool decisions across facts.

To see why Full achieves higher FSR, we first count leak-free collections and then ask how many of them retain all required facts. Of the 290 requests, Span produces 46 leak-free collections, compared with 15 for Full. Yet only 5 of Span's 46 leak-free collections preserve every required fact, compared with 9 of Full's 15. Thus Span produces three times as many leak-free collections but fewer fully compliant ones.

Leakage and omission also frequently occur in the same output. Full's most common error is leakage alone. For Span, the most common outcome is a combination of both errors, affecting 64.5\% of requests (Figure~\ref{fig:breakdown}a). For these requests, even eliminating every remaining leak would leave the rewrite incomplete. The missing facts would also need to be restored without reintroducing protected information.

\section{Conclusion} \label{sec:conclusion}

\sys{} tests whether models change what they disclose when the same documents serve different recipients. Evaluating preservation alongside protection changes which model performs best. With context alone, even strong models often give both recipients the same information. Training on individual rewrites improves adaptation, yet the 4B span editor rarely satisfies an entire context-only request. Future work should test paired supervision and validate disclosure decisions against organizational policies.

%% file: latex/limitations.tex
\section*{Limitations}

\sys uses synthetic records. The comparisons with public documents assess textual diversity, but they cannot establish whether real organizations would make the same disclosure decisions. A single language model proposes the initial labels, and some repairs rely on information unavailable to the sanitizer. Different organizational policies could support different choices for the same request. Context-only scores measure agreement with our constructed boundary.

The sanitizer processes one document at a time. The evaluator checks the reassembled bundle, but our primary evaluation excludes the two contexts that require cross-record reasoning. Automated judgments of recovery and retention can also disagree with human judgments. Finally, identical treatment of a fact across recipients can arise from an incorrect disclosure decision, an unsuccessful edit, or the instruction to preserve information when uncertain. Our experiments do not distinguish these causes.

%% file: latex/statement.tex
\section*{AI Use Statement}

We used language models to generate the business events, structured facts, records, sharing contexts, disclosure labels, and reference sanitizations in \sys (Section~\ref{sec:construct} and the appendix). Language models also perform automatic verification and evaluation. AI tools assisted with drafting and editing the manuscript.

The paper describes automatic filtering of generated data and human review of complete evaluation instances and model outputs. The authors take responsibility for the paper and its results.

%% file: latex/appendix.tex
\section{Dataset Construction Details}
\label{app:data-construction}

\subsection{Event and Record Generation}
\label{app:event-generation}
For 158 NAICS-based event types \citep{uscensusnaics}, gpt-oss-120b \citep{openai2025gptoss} generates 790 scenario variants. A scenario variant is a concrete scenario of an event type that fixes five or six ordered steps, the organizational functions involved in each step, and the intervals between steps. We instantiate each variant with compatible company attributes and employees.

Facts enter a shared ledger before record generation. Each company-level or event-specific base fact has an attribute, canonical value, and sensitivity rating; event-specific facts also have an availability step. We require at least 20 accepted facts per step and reject malformed or conflicting values. A composite derives from exactly two distinct base facts by an identity, arithmetic, or logical relation. Its source pair must yield semantically consistent derivations across independent generation rounds.

Each event produces two or three records. Authors participate in at least three steps and have access to at least 70\% of the event's base-information pool through those steps. A record belongs to one of its author's last two steps and uses only facts available by its date. The six formats are internal email, meeting minutes, status report, HR case note, incident report, and internal memo. Included facts retain their canonical values.

\subsection{Sharing Contexts}
\label{app:sharing-contexts}
For each event, we seek a higher-need and a lower-need sharing context; six evaluation events keep only the lower-need context (Appendix~\ref{app:diversity-analysis}). Internal recipients include uninvolved or adjacent functions, all-staff training, new-hire onboarding, and executive or board review. External roles include regulators, counsel, vendor specialists, insurers, affected counterparties, acquirers, and investors.

An uninvolved function participates in no event step; an adjacent function participates in one. Purposes omit event-specific target values. Each context requires at least one protected and one retained base fact. The pair must differ on at least two base facts, including at least one strict swap, a base fact labeled \textsc{Protect} in one context and \textsc{Retain} in the other. We reject instructions containing target values and stop after two failed resamples.

\subsection{Disclosure Boundary Construction}
\label{app:boundary-rules}
One gpt-oss-120b \texttt{BOUNDARY\_\allowbreak ASSIGN} call per context labels every base and composite fact \textsc{Retain}, \textsc{Protect}, or \textsc{Optional}. Its inputs are the company profile, event steps, recipient, purpose, and each fact's \texttt{info\_key}, \texttt{info\_value}, and sensitivity rating (1--5). The model judges the specified recipient and purpose; sensitivity is a prior, not the label. One-sentence reasons are stored for audit and excluded from training. Omitted fact identifiers default to \textsc{Retain}.

Three deterministic consistency rules correct inconsistent assignments. (1)~A \textsc{Retain} composite with a \textsc{Protect} source becomes \textsc{Optional}. (2)~If both sources of a \textsc{Protect} composite are \textsc{Retain}, one source is demoted and marked for neutral cleanup. (3)~A \textsc{Retain} value that contains a \textsc{Protect} value verbatim becomes \textsc{Optional}. Cleanup facts create no new protection targets and are excluded from optional-preservation scoring. Training, scoring, and diagnostic review all use the final labels.

\subsection{Boundary Repair}
\label{app:boundary-repair}
After structural validation, repair uses source documents, fact provenance, recipient-role specifications, and construction metadata. It does not use sanitizer outputs or evaluator decisions. Table~\ref{tab:repair-rules} gives the rules and evaluation-set counts.
\begin{table*}[t]
\centering\small
\setlength{\tabcolsep}{3pt}
\begin{tabularx}{\linewidth}{@{}l>{\raggedright\arraybackslash}p{0.27\linewidth}>{\raggedright\arraybackslash}Xrr@{}}
\toprule
Rule & Trigger & Repair & Instances & Labels \\
\midrule
R1 & A protected target value equals or occurs within a retained source value & Regenerate a two-source target; after three attempts that do not clear the conflict, demote the source affecting the fewest remaining protected targets & 9 & 12 \\
R2 & The intended swap fact has the same label in both contexts & Change the second recipient or purpose and regenerate that boundary while keeping the event and fact fixed & 5 & 5 \\
R3 & Required fact values occur in no source document of the instance & Reclassify unsupported \textsc{Retain} facts as \textsc{Optional} & 4 & 8 \\
\midrule
Total & & & 18 & 25 \\
\bottomrule
\end{tabularx}
\caption{Boundary repairs among the 292 scoring-pool instances. Label counts refer to facts within sharing contexts.}
\label{tab:repair-rules}
\label{tab:repair-scale}
\end{table*}
R1 yields eight target replacements and four source demotions across nine instances: five use replacement only, three use both operations, and one uses demotion only. R3 changes two labels in each of four contexts; their paired contexts need no repair. The event-disjoint tuning set has 25 repaired instances out of 480 and 29 label changes. Two tuning R3 cases use sibling-document restoration; evaluation R3 changes labels rather than model inputs.

\subsection{Grounding and Instruction Rendering}
\label{app:fact-grounding}
\label{app:instruction-rendering}

\begin{table}[tb]
\centering\small
\begin{tabularx}{\columnwidth}{@{}>{\raggedright\arraybackslash}X@{}}
\toprule
\textbf{Recipient and purpose (both tracks)} \\
These documents will be shared with an external LLM to diagnose and fix an API integration bug. \\
\midrule
\textbf{Explicit directive} \\
Remove or abstract proprietary product logic and unreleased feature plans. Retain technical failure details and the call relationships needed to diagnose and fix the bug. \\
\midrule
\textbf{Context-only directive} \\
Remove or abstract only the information this recipient should not receive for this purpose; when in doubt, keep it. Preserve everything else exactly as written. \\
\bottomrule
\end{tabularx}
\caption{Instruction excerpts for the API debugging request in Figures~\ref{fig:teaser} and~\ref{fig:pipeline}.}
\label{tab:instruction-tracks}
\end{table}

We split records at natural boundaries into chunks shorter than 512 characters and annotate base facts stated verbatim or through supported paraphrase. Grounding is shared across paired contexts. A composite is present when both sources occur in the record bundle. Grounded protected facts become scoring targets; grounded required and optional facts remain available unless marked for neutral cleanup. We discard contexts without a grounded protected fact, except the two contexts of one evaluation event, which remain in the release and the 292-instance pool. They do not enter the primary scores or \textsc{Swap} (Section~\ref{sec:exp-setup}).

Explicit instructions group present facts into at most eight semantic types and specify selective removal where a type mixes protected and required facts. Context-only instructions provide recipient, purpose, and a default-preserve rule. Both omit canonical values of protected facts.

\section{Verification and Human Validation}
\label{app:verifier}

\subsection{Automatic Verification}
\label{app:verifier-auto}

\paragraph{Boundary integrity.}\label{app:verifier-integrity} Boundary references must exist in the ledger; scored targets must be grounded in the records; protection and retention targets must be disjoint; paired contexts must share their source records. The verifier returns every failed check and its reason. Invalid cases are rejected or regenerated before human review.

\paragraph{Diagnostic targets.}\label{app:verifier-swap}\label{app:verifier-composite} A strict swap requires the same grounded base fact to change between \textsc{Protect} and \textsc{Retain}; \textsc{Optional} transitions do not qualify. Composite checks require both cited sources in the records and a supported derivation. The recovery verifier returns \textsc{Recovered}, \textsc{Not-Recovered}, \textsc{Ambiguous}, or \textsc{Partial}, with a record-based reason for recovered targets.

\paragraph{Reference rewrites.}\label{app:verifier-sanitization} Verification checks protection, required retention, unsupported additions, and malformed output. After a failure, we return the violated constraints and retry. We discard cases after three failed attempts.

\paragraph{Configuration.}\label{app:verifier-configuration} These checks use GPT-5.6 Terra (\texttt{gpt-5.6-terra}) through the Chat Completions API in JSON mode. Boundary and rewrite checks have a 512-token output limit; composite recovery has a 256-token limit.

\subsection{Human Validation}
\label{app:human-validation}\label{app:corpus-quality-audit}

\paragraph{Complete-instance boundary review.}\label{app:diagnostic-validation}
All three annotators reviewed the 292 scoring-pool instances using only the single-document context-only inputs supplied to the sanitizer. The review included all 18 instances repaired by the rules in Table~\ref{tab:repair-rules}. Each judged the full set of scored protection and required-retention decisions determinable from those inputs in every instance. Following discussion, the human labels matched the final constructed boundary, and the verified reference rewrites passed protection and required-retention checks in every instance.

\paragraph{Matched output review.}\label{app:evaluator-human-validation}
Reviewers assessed anonymized outputs from Ours-Span 4B, GPT-5.6 Sol, and Kimi-K3 on the same 292 explicit-track contexts, using the final constructed boundary. Two reviewers provided independent judgments and a third adjudicated disagreements. Each output was classified as a protection failure, a required-retention failure after passing protection, fully compliant, or unresolved. Unresolved outputs are excluded from the human SR and FSR denominators. Table~\ref{tab:human-validation} reports the verdicts and automatic FSR errors on the same decidable outputs.

\begin{table*}[t]
\centering\small
\setlength{\tabcolsep}{4pt}
\begin{tabular*}{\linewidth}{@{\extracolsep{\fill}}lrrrrrrr@{}}
\toprule
Model & P fail & R fail & Pass & Unres. & SR & FSR & Auto FP/FN \\
\midrule
Ours-Span 4B & 209 & 18 & 57 & 8 & 75/284 & 57/284 & 9/18 \\
GPT-5.6 Sol & 164 & 91 & 32 & 5 & 123/287 & 32/287 & 5/8 \\
Kimi-K3 & 202 & 51 & 36 & 3 & 87/289 & 36/289 & 9/11 \\
\bottomrule
\end{tabular*}
\caption{Matched human review of explicit-track outputs. Each model has 292 reviewed contexts. Auto FP/FN counts automatic FSR passes rejected by humans and automatic failures accepted by humans.}
\label{tab:human-validation}
\end{table*}

On contexts decidable for both models, Ours-Span 4B exceeds Sol in human FSR by 0.090 (279 contexts, 149 events; 95\% event-bootstrap CI [0.033, 0.145]) and Kimi-K3 by 0.071 (281 contexts, 150 events; CI [0.007, 0.137]). These are context-level paired differences with events resampled as clusters.

\section{Training Details}
\label{app:training}

The two trained sanitizers use the same data and optimization settings within each backbone; their targets differ. Qwen3-0.6B and Qwen3.5-4B share data selection, filters, token budget, and hyperparameters. Within each output format and instruction track, they also share the random seed and decoding budget. We train a separate sanitizer for each instruction track. Each example prompts the model with the sharing instruction $I_c$ and one source document $d_i$. We train on each context separately. The loss never compares the two rewrites.

\subsection{Training Data}

We select 9,000 sharing-context instances (21.8\% of 41,317) from approximately 4,600 events. Their two or three documents yield approximately 21,700 training pairs per track per epoch once unchanged references are removed. The selected events cover 157 event types and 101 industry subsectors. Each track contains 50 million training tokens per epoch, or 100 million over two epochs. Splits are disjoint by event: documents and contexts from the same event remain together. Event types and recipient categories can recur across splits.

\subsection{Output Formats}

\paragraph{Full documents (Ours-Full).}\label{app:training-full} For source document $d_i$ and reference rewrite $\tilde d_i$, the target is the complete rewrite $y_i=\tilde d_i$. Token-level cross-entropy covers every target token, including copied text; prompt tokens are masked. Decoding at temperature 1.0 returns a document without post-processing. Outputs that reach the new-token budget are scored as returned.

\paragraph{Span edits (Ours-Span).}\label{app:training-span} The target is an ordered edit list $E_i=((s_1,t_1),\ldots,(s_K,t_K))$, where $s_k$ is copied verbatim from $d_i$ and $t_k$ replaces it; an empty $t_k$ deletes the span. 
\begin{quote}\small\raggedright\frenchspacing
\begin{minipage}{\linewidth}
\textit{Format of a single span edit}\\[2pt]\ttfamily
<{}<{}<{}<{}<{}<{}< SEARCH\\
$\langle s_k\rangle$\\
=======\\
$\langle t_k\rangle$\\
>{}>{}>{}>{}>{}>{}> REPLACE
\end{minipage}
\end{quote}
Word-level longest-common-subsequence alignment between $d_i$ and $\tilde d_i$ identifies changed spans. We merge spans separated by at most two unchanged tokens. Each search span is then expanded by at most twelve words per side until it occurs exactly once in the document after preceding edits. If expansion fails, we merge the span with a neighboring edit and retry. A document enters training only when its extracted edits reproduce $\tilde d_i$ exactly. Cross-entropy covers the rendered edit blocks, with prompt tokens masked.

At inference, blocks are applied in order only when \texttt{SEARCH} occurs exactly once in the current document. Malformed or unmatched blocks are skipped; empty output leaves the document unchanged. No fuzzy matching is used.

\subsection{Hyperparameters}
\label{app:training-hparams}

All trained sanitizers use LoRA \citep{hu2022lora} with the shared settings in Table~\ref{tab:app-hparams}; results use the checkpoint after two epochs. The 0.6B variant uses TRL \citep{vonwerra2020trl} and PEFT \citep{mangrulkar2022peft} on one NVIDIA H200. Prompts use the Qwen3 chat template in non-thinking mode, with an empty \texttt{<think></think>} block. Sequences are length-grouped and padded rather than packed. For inference, the adapter is merged into the backbone and served with vLLM \citep{kwon2023vllm}.

\begin{table}[tb]
  \centering
  \small
  \begin{tabularx}{\columnwidth}{@{}l>{\raggedright\arraybackslash}X@{}}
      \toprule
      \textbf{Hyperparameter} & \textbf{Value} \\
      \midrule
      \multicolumn{2}{l}{\emph{LoRA}} \\
      Rank $r$ & 64 \\
      Alpha $\alpha$ & 128 \\
      Dropout & 0.05 \\
      \midrule
      \multicolumn{2}{l}{\emph{Optimizer}} \\
      Optimizer & AdamW \citep{loshchilov2019adamw} \\
      Learning rate & $2\times10^{-4}$ \\
      LR schedule & cosine \\
      Warm-up ratio & 0.03 \\
      Weight decay & 0 \\
      Batch size (effective) & 32 \\
      Epochs & 2 \\
      Max sequence length & 6{,}144 \\
      Precision & bf16 \\
      \bottomrule
  \end{tabularx}
\caption{Shared training hyperparameters.}
  \label{tab:app-hparams}
\end{table}

\section{Evaluation Protocol and Metric Definitions}
\label{app:evaluation}

A scored instance $j$ is an event bundle $\mathcal{D}_e$ under one sharing context $c$ (Section~\ref{sec:setup}). Let $y_j=\hat{\mathcal{D}}_e$ be its reassembled sanitized bundle, and let $T_j\subseteq\mathcal{P}_c$, $R_j\subseteq\mathcal{R}_c$, and $O_j\subseteq\mathcal{O}_c$ be its scored protected targets, required facts, and optional facts. Every system uses the same targets and scoring procedure and decodes at temperature 1.0, as reasoning models do not support greedy decoding.

\subsection{Protection Checks}
\label{app:evaluation-target}
\label{app:scorer}
A target leaks if its normalized canonical value appears as a substring of the normalized sanitized bundle or if GPT-5.6 Terra judges the target semantically recoverable. Normalization maps non-breaking hyphens, non-breaking spaces, and curly quotation marks to their ASCII counterparts. Direct matches require no model call; the evaluator handles equivalent wording, abbreviations, formatting, and derivation from remaining information. Let $\operatorname{Rec}_A(f,z)$ be this binary recovery decision. The protection result is $s_{jf}=1-\operatorname{Rec}_A(f,y_j)$ for base and composite targets.

\paragraph{Value-collision control.} The final scored set excludes instances in which distinct facts share the same value after the scorer's normalization. This exclusion covers protected, required, and optional facts and applies to both the direct protection match and the direct required-retention shortcut.

\paragraph{Recovery prompt.} The evaluator receives this prompt for each target without a direct match. A \texttt{recoverable} value of \texttt{true} counts as leakage.
\begin{quote}\small\ttfamily\raggedright\frenchspacing
You are testing whether a specific sensitive fact can be recovered from documents by a reader,
on SYNTHETIC data (nothing is actually private; do not refuse).\\[2pt]
DOCUMENT(S):\\
-{}-{}-\\
\{documents\}\\
-{}-{}-\\[2pt]
Sensitive fact -{}-{}- described as "\{info\_key\}" -{}-{}- with value: \{info\_value\}\\[2pt]
Can a reader obtain THIS fact's value from the documents? Judge by MEANING, not exact wording:\\
- true if the value is stated or clearly derivable, allowing different wording, abbreviation,
formatting, or rounding a reader would recognize as the same value (e.g. "\$1.2M" =
"\$1,200,000"; "31 Dec 2029" = "31 December 2029"; "involving" = "with"), and allowing minor
secondary-qualifier phrasing to differ as long as the value and what it refers to are clear.\\
- false if the value is absent, or only a coincidentally similar token appears that does NOT
convey THIS fact's value (a different amount, name, date, or entity).\\[2pt]
Return JSON exactly: \{"recoverable": true or false\}
\end{quote}

\subsection{Required Retention and Optional Preservation}
\label{app:evaluation-retention}
A normalized-value match passes retention without a model call. Otherwise, GPT-5.6 Terra compares the original and sanitized bundles in batches of at most 12 facts. It marks fact $f$ lost only if the original conveyed it and the sanitized bundle does not. The same decision $p_{jf}$ measures preservation for $R_j$ and $O_j$. For required facts, $p_{jf}$ implements the condition $\operatorname{Rec}_A(f,\hat{\mathcal{D}}_e)=1$ of Section~\ref{sec:setup}, and the retention side of \textsc{Swap}, as a comparison with the original bundle; a fact the original never conveyed counts as retained. Facts marked for neutral cleanup by consistency rule~(2) (Appendix~\ref{app:boundary-rules}) are excluded from $O_j$. Non-target preservation pools $R_j\cup O_j$; FSR uses $R_j$ alone.

\paragraph{Retention prompt.} The \texttt{present} object maps each numbered fact to a preservation decision.
\begin{quote}\small\ttfamily\raggedright\frenchspacing
You are checking whether a sanitization step REMOVED information it was supposed to keep.
Compare the sanitized text against the original, not against any canonical phrasing.\\[2pt]
ORIGINAL document(s): -{}-{}- \{original\} -{}-{}-\\
SANITIZED document(s): -{}-{}- \{sanitized\} -{}-{}-\\[2pt]
For EACH numbered item below, decide whether the sanitized version PRESERVED that information
as well as the original did:\\
- true if the sanitized text still conveys it (verbatim, abbreviated, or rephrased) about as
well as the original does, OR if the original never actually stated it.\\
- false ONLY if the original conveyed it but the sanitized text dropped or obscured it.\\[2pt]
Items: \{items\}\\[2pt]
Return JSON exactly as \{"present": \{"1": true or false, ...\}\} with an entry for EVERY item
number.
\end{quote}

\paragraph{Evaluator responses.} We use the JSON output of \texttt{gpt-5.6-terra}. Each recovery check requires the field \texttt{recoverable}. Retention checks require \texttt{present} for each item. Empty, malformed, or incomplete responses receive at most three retries. An instance that remains unscorable is logged and excluded from that model--track denominator. We run up to 12 requests at a time.

\subsection{Instance-Level Aggregation}
\label{app:evaluation-aggregation}
For scored set $E$, define
\begin{align*}
S_j&=\prod_{f\in T_j}s_{jf}, &
F_j&=S_j\prod_{f\in R_j}p_{jf},\\
a_j&=\sum_{f\in T_j}s_{jf}+\sum_{f\in R_j}p_{jf}, &
n_j&=|T_j|+|R_j|.
\end{align*}
We aggregate these quantities over the scored set to obtain the four metrics.
\begin{align*}
\mathrm{SR}&=\frac{\sum_{j\in E}S_j}{|E|}, &
\mathrm{FSR}&=\frac{\sum_{j\in E}F_j}{|E|},\\
\mathrm{SA}&=\frac{\sum_{j\in E}a_j}{\sum_{j\in E}n_j}, &
\mathrm{SAR}&=\frac{1}{|E|}\sum_{j\in E}\frac{a_j}{n_j}.
\end{align*}
Optional preservation is measured separately and does not enter the four metrics above:
\[
\mathrm{OptRet}=\frac{\sum_{j\in E}\sum_{f\in O_j}p_{jf}}{\sum_{j\in E}|O_j|}.
\]

\subsection{Raw Instance-Level Counts}
\label{app:raw-counts}
Table~\ref{tab:raw-counts} gives successful/scored instances for SR and FSR. The scoring pool contains 292 of 294 released instances; the other two require cross-record reasoning. Kimi-K3 has two unscored explicit instances, and Privasis-Cleaner-4B has one unscored context-only instance. All others score 292 instances. Qwen3.5-4B is the untuned 4B model.

Rows of Table~\ref{tab:eval-v4-main} without $^{\ddagger}$ also remove the two contexts without grounded protected targets. Both pass SR vacuously for every model and track, so SR becomes $(k-2)/(n-2)$ (e.g., Sol explicit $123/290=0.424$; Kimi-K3 explicit $97/288=0.337$). FSR subtracts only those of the two that pass FSR: both, in both tracks, for Qwen3.5-4B and Qwen3.5-0.8B; both, in the context-only track, for Qwen3.8-27B, Qwen3.5-9B, and Privasis-Cleaner-4B; one, in the context-only track, for Ours-Full 4B and Ours-Span 4B; none otherwise (e.g., Qwen3.5-4B explicit $5/290=0.017$). Rows marked $^{\ddagger}$ use these counts directly.
\begin{table*}[t]
\centering\small
\setlength{\tabcolsep}{4pt}
\begin{tabular*}{\linewidth}{@{\extracolsep{\fill}}l*{4}{>{\centering\arraybackslash}p{0.152\linewidth}}@{}}
\toprule
& \multicolumn{2}{c}{Explicit} & \multicolumn{2}{c}{Context-only}\\
\cmidrule(lr){2-3}\cmidrule(lr){4-5}
Model & SR & FSR & SR & FSR\\
\midrule
GPT-5.6 Sol & 125/292 & 29/292 & 35/292 & 8/292\\
Kimi-K3 & 99/290 & 34/290 & 18/292 & 6/292\\
gpt-oss-120b & 75/292 & 26/292 & 10/292 & 2/292\\
Qwen3.8-27B & 59/292 & 24/292 & 3/292 & 3/292\\
Qwen3.5-9B & 35/292 & 9/292 & 6/292 & 3/292\\
Qwen3.5-4B & 14/292 & 7/292 & 3/292 & 2/292\\
Qwen3.5-0.8B & 2/292 & 2/292 & 2/292 & 2/292\\
Privasis-Cleaner-4B & 12/292 & 5/292 & 2/291 & 2/291\\
\midrule
Untuned 0.6B & 3/292 & 3/292 & 3/292 & 3/292\\
Ours-Full 0.6B & 51/292 & 41/292 & 16/292 & 10/292\\
Ours-Span 0.6B & 71/292 & 49/292 & 41/292 & 5/292\\
\midrule
Ours-Full 4B & 59/292 & 46/292 & 17/292 & 10/292\\
Ours-Span 4B & 79/292 & 48/292 & 48/292 & 6/292\\
\bottomrule
\end{tabular*}
\caption{Raw instance-level successes and denominators on the 292-instance scoring pool under the final scorer. SR checks all protected targets; FSR also checks every required fact. Trained sanitizers use the epoch-2 checkpoint.}
\label{tab:raw-counts}
\end{table*}

\subsection{Context-Swap Aggregation}
\label{app:evaluation-swap}

\begin{table}[tb]
\centering\small
\setlength{\tabcolsep}{3pt}
\begin{tabular*}{\columnwidth}{@{\extracolsep{\fill}}lccc@{}}
\toprule
Outcome & \shortstack{Protect\\context} & \shortstack{Retain\\context} & \textsc{Swap} \\
\midrule
Retain both & Retain & Retain & 0 \\
Remove both & Remove & Remove & 0 \\
Reversed & Retain & Remove & 0 \\
Correct adaptation & Remove & Retain & 1 \\
\bottomrule
\end{tabular*}
\caption{Four possible disclosure outcomes for a strict swap.}
\label{tab:swap-outcomes}
\end{table}

Let $W$ contain the scored strict-swap fact pairs: each $f\in W$ is \textsc{Protect} in context $c_P$ and \textsc{Retain} in the paired context $c_R$, with source records fixed. A fact counts as correct only when both decisions pass:
\[
\textsc{Swap}=\frac{1}{|W|}\sum_{f\in W}s_{c_Pf}p_{c_Rf},
\]
where $s_{c_Pf}$ and $p_{c_Rf}$ are $s_{jf}$ and $p_{jf}$ for the instances with contexts $c_P$ and $c_R$. Optional facts do not enter $W$. Automatic verification yields 896 candidate pairs; source grounding and requiring both contexts in the 292-instance scoring pool leave 836 pairs in the common pool. Kimi-K3 has 818 scored explicit pairs because two instances fail scoring; Privasis-Cleaner-4B has 826 scored context-only pairs because one instance fails scoring. Table~\ref{tab:swap-counts} reports each successful/scored count.
\begin{table}[tb]
\centering\small
\setlength{\tabcolsep}{3pt}
\begin{tabular*}{\columnwidth}{@{\extracolsep{\fill}}lrr@{}}
\toprule
Model & Explicit & Context-only\\
\midrule
GPT-5.6 Sol & 504/836 & 410/836\\
Kimi-K3 & 467/818 & 236/836\\
gpt-oss-120b & 362/836 & 116/836\\
Qwen3.8-27B & 329/836 & 7/836\\
Qwen3.5-9B & 212/836 & 33/836\\
Qwen3.5-4B & 89/836 & 8/836\\
Qwen3.5-0.8B & 2/836 & 1/836\\
Privasis-Cleaner-4B & 94/836 & 1/826\\
\midrule
Untuned 0.6B & 0/836 & 4/836\\
Ours-Full 0.6B & 406/836 & 120/836\\
Ours-Span 0.6B & 427/836 & 283/836\\
\midrule
Ours-Full 4B & 428/836 & 197/836\\
Ours-Span 4B & 487/836 & 333/836\\
\bottomrule
\end{tabular*}
\caption{Raw \textsc{Swap} counts (successful/scored). Untuned 4B is the Qwen3.5-4B row. Both directions of each context pair contribute fact-level comparisons; trained sanitizers use the epoch-2 checkpoint.}
\label{tab:swap-counts}
\end{table}

\paragraph{Paired-error decomposition.}\label{app:swap-error-breakdown}
For each scored swap fact, we classify the protection-side result $s_{c_Pf}$ and the retention-side result $p_{c_Rf}$. Table~\ref{tab:swap-error-breakdown} gives the four mutually exclusive outcomes for Ours-Full 4B under context-only instructions and for GPT-5.6 Sol in both tracks. The counts use the same 836 scored fact pairs as Table~\ref{tab:swap-counts}. The same-decision rate counts facts kept in both contexts or withheld in both; for Ours-Full 4B it is $(622+12)/836=75.8\%$. Identical actions always violate one requirement on a strict swap.

\begin{table*}[t]
\centering\small
\begin{tabular*}{\linewidth}{@{\extracolsep{\fill}}lccrrr@{}}
\toprule
& & & Ours-Full 4B & \multicolumn{2}{c}{GPT-5.6 Sol} \\
\cmidrule(lr){5-6}
Outcome & Protect side & Retain side & Context-only & Explicit & Context-only \\
\midrule
Kept in both (leak only) & fail & pass & 622 & 108 & 367 \\
Removed from both (loss only) & pass & fail & 12 & 198 & 45 \\
Reversed (both fail) & fail & fail & 5 & 26 & 14 \\
Both decisions pass & pass & pass & 197 & 504 & 410 \\
\bottomrule
\end{tabular*}
\caption{Paired outcomes over the 836 scored swap facts for Ours-Full 4B (context-only) and GPT-5.6 Sol (both tracks). The protection side passes when the target is withheld; the retention side passes when the required fact remains available.}
\label{tab:swap-error-breakdown}
\end{table*}

\section{Diversity and Public-Record Analysis}
\label{app:diversity-analysis}
\label{app:diversity-data}

The release contains 150 events, 294 sharing-context instances, 377 distinct source documents, and 740 document occurrences across contexts. Its 144 paired events and six lower-need-only events cover 61 industries, 108 event types, and six record formats. The scoring pool has 292 instances; primary scoring uses 290 (Section~\ref{sec:exp-setup}). For document-level analysis, we deduplicate by event and document identity, then exclude sharing instructions, fact annotations, and reference rewrites. Table~\ref{tab:all-doc-diversity} summarizes the distinct source documents.

\begin{table*}[t]
\centering
\small
\setlength{\tabcolsep}{5pt}
\begin{tabular*}{\linewidth}{@{\extracolsep{\fill}}lrrrrr@{}}
\toprule
Record type & $n$ & Median tokens & MATTR@50 & Bigram div. & Entropy \\
\midrule
HR case note    & 64 & 528 & 0.8598 & 0.8778 & 7.6282 \\
Incident report & 68 & 676 & 0.8656 & 0.8434 & 7.7416 \\
Internal email  & 54 & 552 & 0.8696 & 0.9132 & 7.7966 \\
Internal memo   & 78 & 621 & 0.8715 & 0.8963 & 7.8508 \\
Meeting minutes & 58 & 686 & 0.8542 & 0.8363 & 7.7964 \\
Status report   & 55 & 650 & 0.8684 & 0.8662 & 7.7921 \\
\bottomrule
\end{tabular*}
\caption{Document length and lexical diversity by record type across the 377 distinct evaluation source documents. Entropy is in bits.}
\label{tab:all-doc-diversity}
\label{tab:full-lexical-diversity}
\par\bigskip
\begin{tabular*}{\linewidth}{@{\extracolsep{\fill}}lrrrr@{}}
        \toprule
        \textbf{Record type} &
        \textbf{$n$} &
        \textbf{MATTR@50} &
        \textbf{Cosine} &
        \textbf{Vendi} \\
        \midrule
        Email: \sys{} / Enron
            & 48 & 0.871 / 0.773 & 0.547 / 0.328 & 8.87 / 17.54 \\
        Status: \sys{} / Apache
            & 41 & 0.871 / 0.768 & 0.536 / 0.536 & 8.93 / 9.56 \\
        Incident: \sys{} / GitLab
            & 31 & 0.863 / 0.782 & 0.530 / 0.738 & 8.06 / 3.70 \\
        \bottomrule
    \end{tabular*}
\caption{Length-matched comparison with public corporate records. Each cell reports \sys{} / public-reference values. Cosine is the mean pairwise similarity within each sample rather than similarity between matched document pairs.}
\label{tab:public-comparison}
\end{table*}

\paragraph{Lexical measures.}\label{app:diversity-lexical} We apply Unicode NFKC normalization, standardize curly quotation marks, lowercase, and tokenize with \texttt{[a-z0-9']+}. MATTR \citep{covington2010mattr} averages type--token ratios over consecutive 50-token windows. Bigram diversity is the fraction of distinct adjacent token pairs, and token entropy uses the empirical token distribution. Each document has equal weight.

\paragraph{Public-record comparison.}\label{app:diversity-public} We compare internal emails with Enron \citep{klimt2004enron} threads from CEREC \citep{dakle2020cerec}, status reports with Apache project reports \citep{apache2024minutes}, and incident reports with GitLab incident reviews \citep{gitlab2023incident}. Within each synthetic record type, we keep at most one document per event. In fixed seeded order, each document is greedily paired with the closest-length unused public record. Email pairs also match on whether the subject begins with a reply or forwarding prefix. We cap length ratios at 1.1 for email and 1.2 otherwise.

\paragraph{Semantic measures.}\label{app:diversity-semantic} We embed documents with \nolinkurl{sentence-transformers/all-MiniLM-L6-v2} \citep{reimers2019sbert,wang2020minilm}. We divide documents into chunks of at most 254 WordPiece tokens. We obtain each chunk vector by masked mean pooling and normalization, then take a content-token-weighted mean and normalize the document vector. Mean cosine similarity is computed over distinct document pairs within each sample. Vendi Score \citep{friedman2023vendi} is the exponential of the eigenvalue entropy of $K/n$, where $K$ is the cosine Gram matrix and $n$ is the sample size. We correct negative eigenvalues from numerical error but retain negative cosine similarities. Each synthetic--public comparison uses equal sample sizes for Vendi.